\pdfoutput=1
\documentclass[11pt,letterpaper]{article}

\usepackage[T1]{fontenc}
\usepackage[utf8]{inputenc}
\usepackage{times}

\usepackage{amsmath,amssymb}
\usepackage[textwidth=6.1in,textheight=9in,columnsep=0.25in,top=1in,headheight=14pt,headsep=14pt,footskip=28pt]{geometry}
\usepackage{microtype}
\usepackage{booktabs}
\usepackage[dvipsnames]{xcolor}
\usepackage[hypcap=false,font=small,labelfont=bf,labelsep=period,skip=5pt]{caption}
\usepackage{enumitem}
\usepackage{titlesec}
\usepackage{fancyhdr}
\usepackage[round,authoryear]{natbib}

\usepackage{tikz}
\usepackage{url}
\usepackage[hyperfootnotes=false,colorlinks=true,linkcolor=MidnightBlue,citecolor=MidnightBlue,urlcolor=MidnightBlue]{hyperref}

\usetikzlibrary{arrows.meta,positioning,calc}

\definecolor{cDense}{HTML}{9AA0A6}
\definecolor{cBase}{HTML}{8FB8DE}
\definecolor{cOurs}{HTML}{1F4E89}
\definecolor{cAlt}{HTML}{B95623}

\hypersetup{
  pdftitle={Static Direction Selection for Compressed Key Caches},
  pdfauthor={Aashka Shah, Samatva Kasat}
}

\titleformat{\section}{\large\bfseries}{\thesection.}{0.6em}{}
\titleformat{\subsection}{\normalsize\bfseries}{\thesubsection.}{0.6em}{}
\titlespacing*{\section}{0pt}{1.6ex plus .5ex minus .2ex}{0.9ex plus .2ex}
\titlespacing*{\subsection}{0pt}{1.3ex plus .4ex minus .2ex}{0.6ex plus .2ex}
\titlespacing*{\paragraph}{0pt}{0.8ex plus .3ex minus .2ex}{0.7em}
\setlist{itemsep=1.5pt,topsep=1pt,parsep=1pt,leftmargin=1.3em}

\fancypagestyle{first}{\fancyhf{}\fancyfoot[C]{\small\thepage}}

\usepackage{graphicx}

\newcommand{\repo}{\href{https://github.com/samkas125/static_direction_kv/tree/2da79260af6fc97bcddab6a7ae6073089fdb3c79}{\texttt{samkas125/static\_direction\_kv} (2da7926)}}
\begin{document}
\begin{center}
{\LARGE\bfseries Static Direction Selection for Compressed Key Caches\par}
\vspace{13pt}
{\large Aashka Shah\textsuperscript{*}\qquad Samatva Kasat\textsuperscript{*}}\\[3pt]
Carnegie Mellon University\\[2pt]
{\small\href{mailto:aashkas@andrew.cmu.edu}{\texttt{aashkas@andrew.cmu.edu}}\qquad\href{mailto:skasat@andrew.cmu.edu}{\texttt{skasat@andrew.cmu.edu}}}\\[4pt]
{\footnotesize\textsuperscript{*}Equal contribution}
\end{center}
\thispagestyle{first}
\begin{center}
\begin{minipage}{0.94\linewidth}
\small
\textbf{Abstract}\par\smallskip
A language model can save memory by storing only part of each attention key as it reads a long document. Which parts will matter when the question arrives? We use example queries to choose a fixed set of directions to keep, without changing the basis or the storage budget. Our primary experiment found no clear benefit from modeling how errors from discarded directions interact. A simpler rule ranks directions by their average squared contribution to attention scores. In an exploratory test on Qwen3-4B-Base, this rule improved catalog lookup by about three percentage points over the fitted order when we rephrased the questions and moved the target records. Most of the gain remained when surviving directions kept their original precision. The improvement did not transfer reliably to broader long-context tasks.
\end{minipage}
\end{center}

\section{Introduction}
Imagine asking for the color of record 48126 in a long catalog. Most of the document consists of nearly identical sentences. To answer, the model has to distinguish the requested identifier from hundreds of others, then return a single word. A direction that contributes little to attention on ordinary prose could be useful for making that distinction.

Many compression methods project keys into a new basis and keep its leading coordinates \citep{saxena2024eigen,palu}. Suppose a cache can store 80 of the 128 coordinates of a key. Even after fixing the basis, the number of slots and the precision of each slot, we still have a choice. We can replace a coordinate that rarely matters for our queries with one that often does.

We study this choice in a controlled setting. We fit a basis on prose, use a small set of examples to select directions, and freeze that selection before evaluating new catalogs. We ask whether we need to consider how directions interact, and how much of a gain comes from changing which directions get the most bits.

Our clearest result comes from separating these decisions. When we changed the question wording and the target locations, a simple ranking improved lookup in every calibration draw on the reference basis. Most of the improvement remained when we left the precision of surviving directions alone. The result gives a practical reason to test the fitted order against the queries a cache will serve.

\textbf{Scope.} The memory saving comes from compressing keys. Selection changes which information we retain at that budget. We study answer quality and make no claim of faster decoding.

Code and per-example results are available at \repo.

\newpage
\section{Which directions earn a slot?}
A key helps determine how much attention a token receives. Each coordinate of a key contributes to its score through a product with a query coordinate. A large key coefficient has little influence if the corresponding query coefficient is usually close to zero. We therefore measure the contributions of the two together.

\begin{center}
\begin{tikzpicture}[
  font=\sffamily\footnotesize,
  box/.style={draw=black!55, rounded corners=2pt, align=center, minimum height=9mm, minimum width=22mm, inner sep=3pt, fill=white},
  sel/.style={box, fill=cOurs!10, draw=cOurs},
  arr/.style={-{Stealth[length=1.8mm]}, semithick, draw=black!70},
  keep/.style={draw=white, fill=cOurs, minimum width=5.6mm, minimum height=5.6mm, inner sep=0pt, text=white},
  drop/.style={draw=white, fill=black!12, minimum width=5.6mm, minimum height=5.6mm, inner sep=0pt, text=black!70},
  swapin/.style={keep, fill=cAlt},
  swapout/.style={drop, draw=cAlt, line width=1pt}
]
  \node[anchor=west] at (0,0.85) {\bfseries\footnotesize Which directions fill the eight slots?};
  \node[anchor=west] at (0,0.1) {Fitted order};
  \foreach \i in {1,...,8} { \node[keep] at (2.1+0.6*\i,0.1) {\i}; }
  \foreach \i in {9,...,12} { \node[drop] at (2.1+0.6*\i,0.1) {\i}; }
  \node[anchor=west] at (0,-1.25) {Full exchange};
  \foreach \i in {1,2,3,4,5,7} { \node[keep] at (2.1+0.6*\i,-1.25) {\i}; }
  \node[swapin] (in1) at (2.1+0.6*6,-1.25) {10};
  \node[swapin] (in2) at (2.1+0.6*8,-1.25) {11};
  \foreach \i in {9,12} { \node[drop] at (2.1+0.6*\i,-1.25) {\i}; }
  \node[swapout] at (2.1+0.6*10,-1.25) {6};
  \node[swapout] at (2.1+0.6*11,-1.25) {8};
  \draw[arr, draw=cAlt] (2.1+0.6*10,-0.2) -- (in1.north);
  \draw[arr, draw=cAlt] (2.1+0.6*11,-0.2) -- (in2.north);
  \node[anchor=west] at (0,-2.6) {Energy ranking};
  \foreach \i/\id in {1/2,2/1,3/3,4/5,5/4,7/7} { \node[keep] at (2.1+0.6*\i,-2.6) {\id}; }
  \node[swapin] at (2.1+0.6*6,-2.6) {10};
  \node[swapin] at (2.1+0.6*8,-2.6) {9};
  \node[swapout] at (2.1+0.6*9,-2.6) {6};
  \node[swapout] at (2.1+0.6*10,-2.6) {8};
  \node[drop] at (2.1+0.6*11,-2.6) {11};
  \node[drop] at (2.1+0.6*12,-2.6) {12};

  \node[keep,minimum width=3mm,minimum height=3mm] at (10.3,0.1) {};
  \node[anchor=west] at (10.5,0.1) {retained};
  \node[drop,minimum width=3mm,minimum height=3mm] at (10.3,-0.35) {};
  \node[anchor=west] at (10.5,-0.35) {omitted};
  \node[swapin,minimum width=3mm,minimum height=3mm] at (10.3,-0.8) {};
  \node[anchor=west] at (10.5,-0.8) {exchanged in};
  \node[swapout,minimum width=3mm,minimum height=3mm] at (10.3,-1.25) {};
  \node[anchor=west] at (10.5,-1.25) {exchanged out};
\end{tikzpicture}

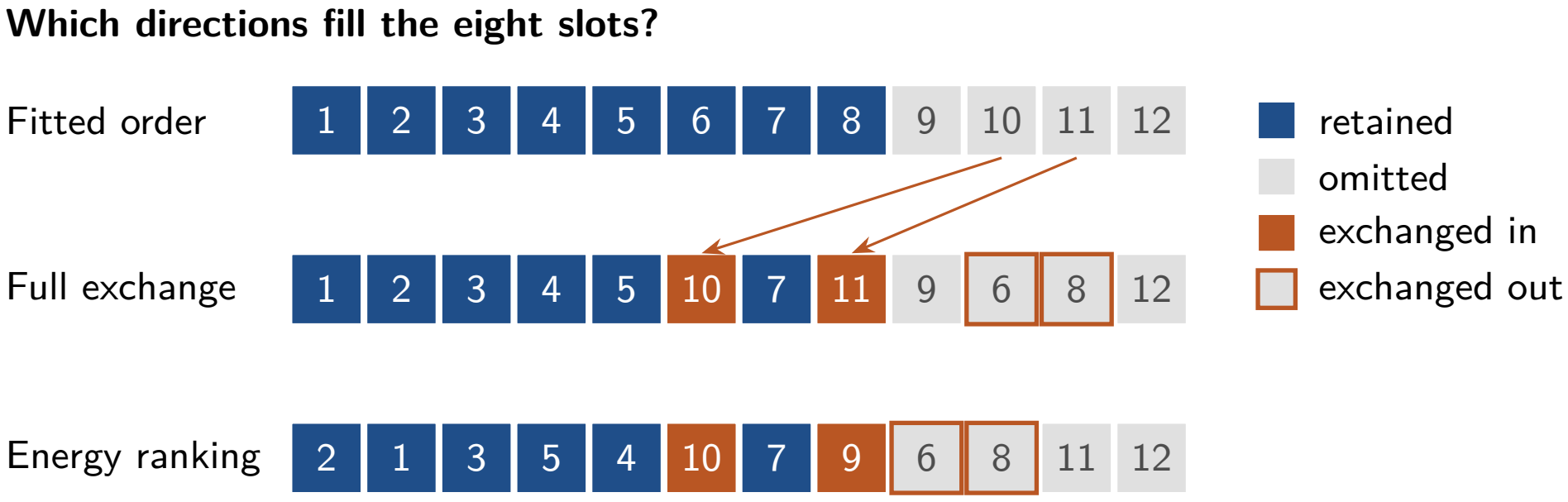
\captionof{figure}{A cache with eight slots and twelve available directions. The exchange rule replaces directions 6 and 8 with 10 and 11. Ranking can choose a different set and reorder the directions that survive. Orange marks incoming directions and outlines mark those displaced.}
\label{fig:overview}
\end{center}

\subsection{Two ways to use example queries}
The simplest approach measures the average squared contribution of each direction on calibration examples. We call this quantity its \emph{energy}. Ranking by energy gives priority to directions that strongly affect the score, regardless of whether they raise or lower it.

That rule can miss a useful cancellation. Suppose two directions contribute $+2$ and $-2$ to a score. Dropping both leaves the score unchanged. Dropping just one changes it by two. If this pattern recurs across queries, a rule that evaluates directions jointly could use its limited slots more effectively.

We test this idea by starting from the fitted order and exchanging one direction at a time. The \emph{full exchange} accounts for cancellation. The \emph{diagonal exchange} uses only individual energies in its objective. Both face identical constraints on prose and code. This comparison isolates the effect of interactions in the objective. Unrestricted energy ranking also removes the constraints and the limit on exchanges.

\subsection{Relation to prior work}
ThinK ranks channels from query and key norms \citep{thin}. GRACE accounts for pairwise interactions when choosing channels to discard \citep{grace}. We study the same issue in a fitted basis using sampled query--key pairs. The map is static, so a new prompt requires no selection pass.

Quantization methods such as KIVI and KVQuant reduce the number of bits used to represent the cache \citep{liu2024kivi,hooper2024kvquant}. Our choice of directions can coexist with scalar quantization. As in work on joint rank and precision allocation \citep{svdq,cobra}, the ordering can also influence bit depth. We test that effect separately.

\newpage
\section{From attention scores to a selection rule}
\subsection{Representing a key}
Rotary position embeddings rotate pairs of coordinates according to token position \citep{su2024roformer}. Following the common-anchor idea in Dual-QK \citep{whang2026dualqk}, we can undo the same rotation on both sides of a dot product. We allow the anchor interval $w_j$ to vary by frequency pair $j$. For a key at position $p$, let $A_p$ rotate each pair by its frequency times $w_j\lfloor p/w_j\rfloor$. Write $\tilde k=A_p^\top k_p$ and $\tilde q=A_p^\top q_t$ for the resulting local coordinates of a post-rotation key and query. Their dot product is unchanged. Our 16K schedule assigns shorter intervals to some frequencies and a global anchor to others. The exact periods are in \href{https://github.com/samkas125/static_direction_kv/blob/2da79260af6fc97bcddab6a7ae6073089fdb3c79/src/static_direction_kv/schedules.py}{the released implementation}.

For each layer and key--value head we fit a mean $\mu$, a square encoder $E$ and its inverse $D$. The cache stores quantized entries of $h=E^\top(\tilde k-\mu)$ at selected indices $S$. Before quantization the score separates into a mean term and individual contributions,
\[
 \frac{\tilde q^\top\tilde k}{\sqrt d}
 =\frac{\tilde q^\top\mu}{\sqrt d}+\sum_{i=1}^d c_i,
 \qquad c_i=\frac{(D\tilde q)_i h_i}{\sqrt d}.
\]
To read the compressed key, we add the mean term to the contributions of $i\in S$, substituting decoded values for $h_i$. This makes the approximation easy to interpret. A term can disappear because we omit its direction, or it can change because we round its coefficient.

We first isolate omission. With $u_i=1$ for omitted directions and zero otherwise, the average squared omission error is
\[
 L(u)=\mathbb E[(u^\top c)^2]=u^\top G u,\qquad G=\mathbb E[cc^\top].
\]
Here $G_{ii}$ is the energy used for ranking. For a diagonal $G$, the loss is the sum of omitted energies. Keeping the $r$ largest therefore minimizes this loss exactly at width $r$. The off-diagonal entries capture reinforcement or cancellation. This objective omits quantization error and later changes to the model's predictions.

\subsection{Why revisit the fitted order?}
Our starting basis weights key reconstruction by query statistics \citep{nova,lesens2026kqsvd}. Let $K$ be the covariance of local keys and $C$ the uncentered second moment of local queries on the fitting sample. With $U$ orthogonal and $\Lambda$ in descending order, we use
\[
 BB^\top=C+\rho I,\quad U\Lambda U^\top=B^\top K B,\quad E=BU,\quad
 \rho=10^{-4}\operatorname{tr}(C)/d.
\]
If queries and keys were independent with those moments, the second moment of each product would factor. The key factor is $E^\top K E=\Lambda$, and the query factor is $DCD^\top=I-\rho DD^\top$. Their entrywise product divided by $d$ gives $G$. At zero ridge with positive definite $C$, $G=\Lambda/d$. Keeping the first $r$ directions then minimizes omission error among subsets of size $r$.

Calibration changes the distribution. Queries and keys come from a common prompt, and each query uses the sampled key's anchor. Even if the two were independent within each prompt and anchor, averaging products of moments can differ from multiplying their averages. Interactions can therefore appear without any semantic dependence.

\newpage
\section{Testing lookup on fresh catalogs}
We use Qwen3-4B-Base \citep{yang2025qwen3}. Each 16,384-token input contains a catalog and one question. A catalog pairs 1,256 distinct five-digit identifiers with single-token colors. We ask about 32 records separately, using the same prefix each time. Each of 16 colors is correct twice. We score the top prediction over the full vocabulary.

\begin{center}
\begin{minipage}{.94\linewidth}
\small\sffamily
\textcolor{cOurs}{\bfseries Example record}\quad The color for record 48126 is blue.\\[5pt]
\textbf{Original}\quad Looking back at the catalog, the color for record 48126 is \ldots\\[3pt]
\textbf{Changed}\quad According to the list, record 48126 has the color \ldots
\end{minipage}
\end{center}
In the original form, we ask about a record near the middle of each of 32 equal bins. In the changed form, we sample a record uniformly within each bin and rephrase the question. We pair forms by generator seed. Moving the targets also changes which records receive balanced labels.

\subsection{What stays fixed}
We fit the basis on two 1,024-token WikiText-103 validation windows \citep{merity2017pointer}. Each calibration draw uses four original-form catalogs, one prose span and one code span. For each example and query head, we sample four old keys uniformly with replacement at each of 96 query positions. We pool the six estimates of $G$ with equal weights.

We prefill the catalog densely, reconstructing compressed keys at positions 8 through 15,871 for evaluation. The first eight keys, the last 512 keys and all values stay in BF16. The fitted order keeps the leading 64 to 96 directions per head, averaging 80. Each retained coefficient uses a fitted scale and a one- to six-bit Gaussian scalar quantizer.

At 384 bits per old key per head on average, this layout reduces the theoretical 16K key--value payload by 39\% relative to BF16. That estimate excludes static maps, working memory and dense copies.

\subsection{How slots are filled} Energy ranking takes the highest-energy directions and assigns the largest bit depths first. For the two exchange rules, replacing retained $i$ with omitted $j$ changes $u$ by $v=e_i-e_j$. The change in objective is
\[
 \Delta L=2v^\top G u+v^\top Gv.
\]
The diagonal rule sets the off-diagonal entries of $G$ to zero in this calculation. We take the best improving swap that keeps both prose and code losses at or below their initial values, always using full matrices for those constraints. Each direction may move once, with up to 12 swaps per head per layer. The incoming direction inherits the slot's bit depth.

\subsection{Study design}
A pilot used 16 catalogs per form. The final study used 128 fresh catalogs per form and five calibration draws, including the three pilot draws. All five share the same fitted basis. Our sole pre-specified comparison was full versus diagonal exchange on changed catalogs. We recorded the design locally, inspected results after draws 0 and 1, and completed all five draws without sequential adjustment. All other comparisons are exploratory.

\newpage
\section{What changes when we select directions?}
On the original catalogs, compression costs about three points of accuracy. Energy ranking and full exchange each recover about half of that loss. Rephrasing the question and moving the records makes lookup harder for every method. It also opens a gap between energy ranking and the two exchange rules.

\begin{center}
\captionof{table}{Exact lookup accuracy on the final Qwen catalogs. The last column compares each selector with the fitted order on the changed form, in percentage points.}
\label{tab:main}
\smallskip
\begin{tabular*}{\linewidth}{@{\extracolsep{\fill}}lrrr@{}}
\toprule
Method & Original (\%) & Changed (\%) & Gain [95\% interval]\\\midrule
Dense &90.36&74.51& ---\\
Fitted order &87.26&74.05& ---\\
Diagonal exchange &88.26&75.12& $+1.07\ [0.24,1.97]$\\
Full exchange &88.82&75.50& $+1.46\ [0.77,2.10]$\\
Energy ranking &88.87&\textbf{77.16}&$+3.12\ [2.43,3.83]$\\
\bottomrule
\end{tabular*}
\end{center}

On the changed form, the fitted order already comes close to dense attention. Ranking still improves accuracy in every calibration draw and finishes above dense on average. Exact lookup rewards the highest-scoring token. A perturbation can reverse a close decision in favor of the correct color even if it makes the full output distribution less faithful to the dense model.

\begin{center}
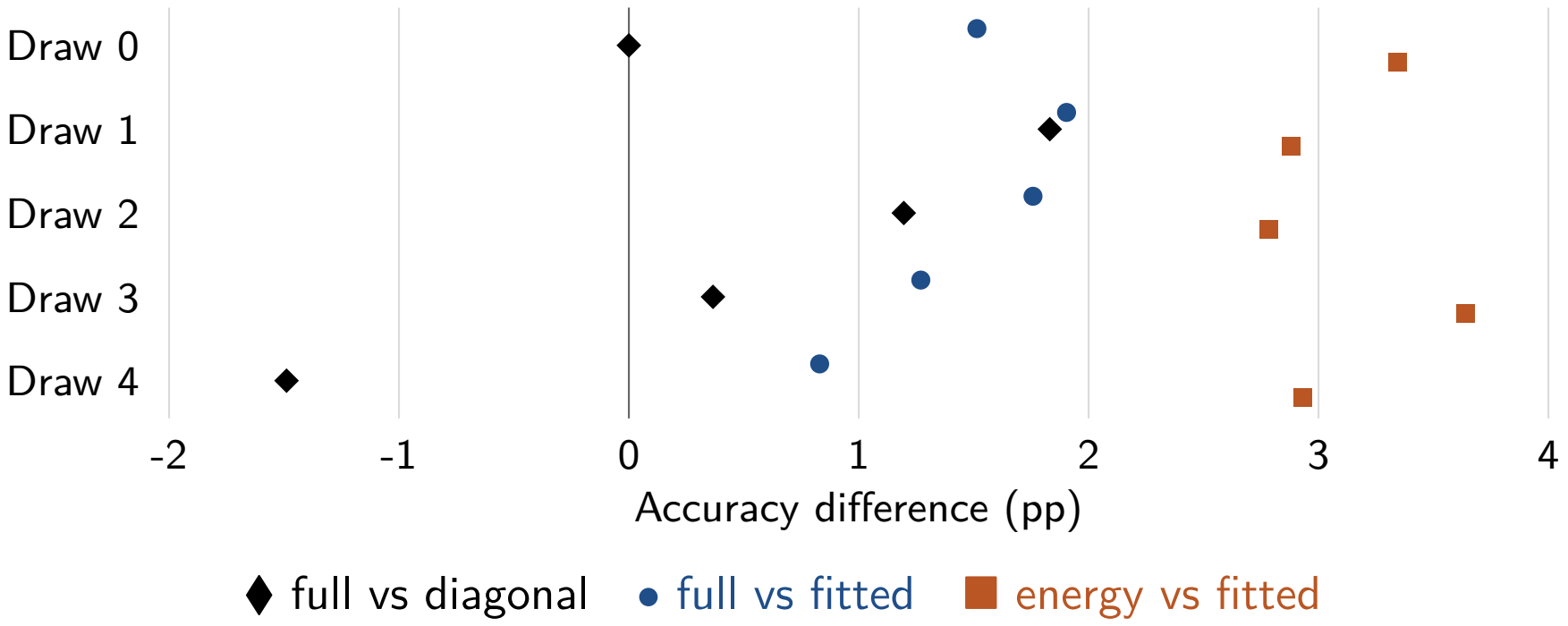

\begin{tikzpicture}[x=1.7cm,y=0.62cm,font=\sffamily\footnotesize]
\foreach \x in {-2,-1,0,1,2,3,4}{
 \draw[black!14] (\x,-.45)--(\x,4.45);
 \node[below] at (\x,-.5) {\x};}
\draw[black!60] (0,-.45)--(0,4.45);
\foreach \d/\a/\b/\c in {0/0/1.514/3.345,1/1.831/1.904/2.881,2/1.196/1.758/2.783,3/.366/1.270/3.638,4/-1.489/.830/2.930}{
\node[left] at (-2.05,4-\d) {Draw \d};
\fill[black] (\a,4-\d) ++(0,2.6pt) -- ++(2.6pt,-2.6pt) -- ++(-2.6pt,-2.6pt) -- ++(-2.6pt,2.6pt) -- cycle;
\fill[cOurs] (\b,4-\d+.2) circle (2pt);
\fill[cAlt] (\c,4-\d-.2) ++(-1.9pt,-1.9pt) rectangle ++(3.8pt,3.8pt);}
\node at (1,-1.55) {Accuracy difference (pp)};
\end{tikzpicture}\\[-1pt]
{\small\sffamily $\blacklozenge$ full vs diagonal\quad \textcolor{cOurs}{$\bullet$ full vs fitted}\quad \textcolor{cAlt}{$\blacksquare$ energy vs fitted}}
\captionof{figure}{Changed catalogs. Each row uses the same 128 catalogs. Squares and circles compare against the fitted order. Diamonds show the primary comparison.}
\label{fig:draws}
\end{center}

\subsection{Do interactions explain the gain?}
The full exchange beats the fitted order in every draw, but its advantage over diagonal exchange reverses in the final draw. The primary estimate is $+0.38$ percentage points (95\% interval $[-0.72,1.38]$, $p=0.474$). Matching exchange counts within each layer and head also leaves the comparison inconclusive. The ranking result cannot settle this question because ranking changes the constraints and bit assignment as well.

For uncertainty estimates, we average questions within each catalog and resample entire catalogs and draws independently with replacement, keeping methods paired. We use 10,000 replicates and pointwise percentile intervals. The two-sided bootstrap tail area uses add-one smoothing. The exploratory ranking gain on changed catalogs survives the repository's Holm correction within the experiment and metric ($p=0.0086$). Five draws give limited information about calibration variability.

\newpage
\section{Where the gain comes from}
\subsection{Which answers change consistently?}
A gain in every draw could come from a different set of corrected answers each time. To check, we counted how often energy ranking changed the correctness of each answer relative to the fitted order. Each of the 4,096 changed-form questions appears once in each draw.

\begin{center}
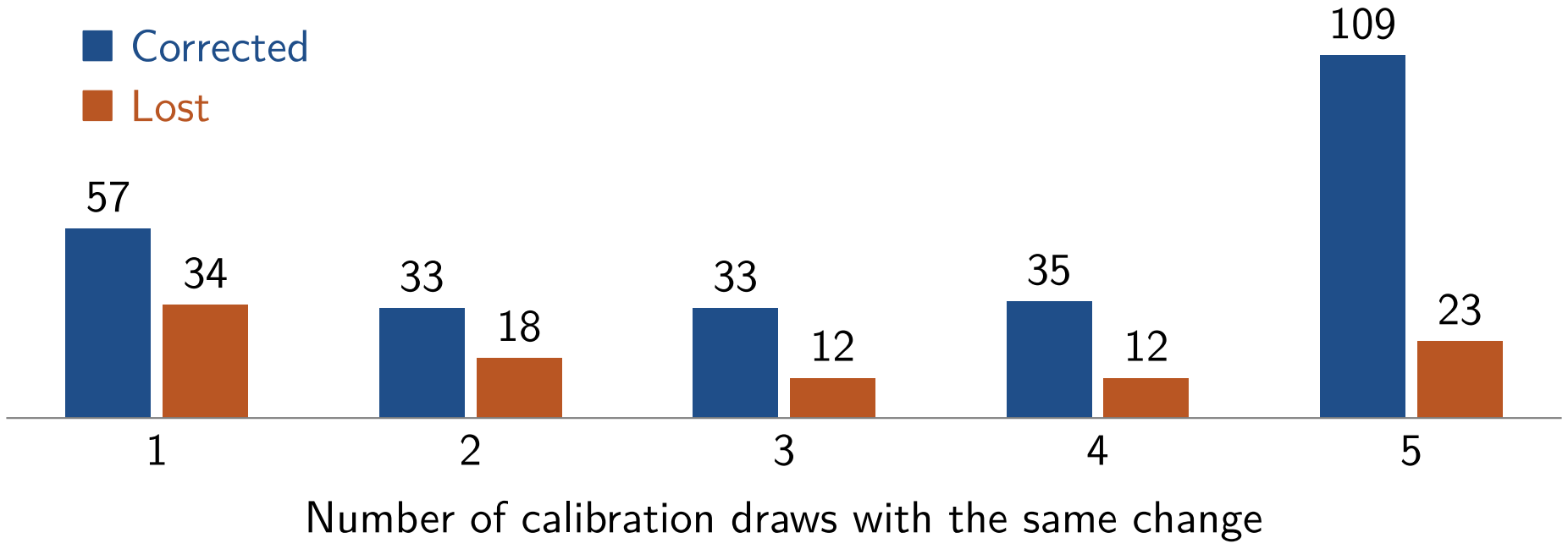

\begin{tikzpicture}[x=2.45cm,y=.026cm,font=\sffamily\small]
\foreach \x/\a/\b in {1/57/34,2/33/18,3/33/12,4/35/12,5/109/23}{
 \fill[cOurs] (\x-.29,0) rectangle (\x-.02,\a);
 \fill[cAlt] (\x+.02,0) rectangle (\x+.29,\b);
 \node[above] at (\x-.155,\a) {\a};
 \node[above] at (\x+.155,\b) {\b};
 \node[below] at (\x,0) {\x};}
\draw[black!50] (.52,0)--(5.48,0);
\node[anchor=west,text=cOurs] at (.7,112) {$\blacksquare$ Corrected};
\node[anchor=west,text=cAlt] at (.7,94) {$\blacksquare$ Lost};
\node at (3,-31) {Number of calibration draws with the same change};
\end{tikzpicture}
\captionof{figure}{How often did ranking correct a mistake or lose a correct answer? Each bar counts distinct questions. Questions whose correctness never changed are omitted.}
\end{center}

Across all five draws, ranking corrects the same 109 mistakes and loses the same 23 correct answers. Together they account for about two thirds of the net gain. They contribute $5(109-23)=430$ of the 638 additional correct responses summed over all draws. This post hoc decomposition identifies repeatable changes on these catalogs. It cannot tell us whether the same directions will matter on a different task.

\subsection{Could reallocating precision explain the gain?}
Ranking also rearranges the available bits. On a separate set of 64 changed catalogs, we preserved the original slots of directions that survived. Incoming directions filled vacancies in descending energy order, starting with the highest available precision. We then compared that assignment with reordering the entire selected set.

\begin{center}
\captionof{table}{Accuracy (\%) over three draws on the same catalogs. Each row fixes the selected directions. Changes use unrounded scores.}
\smallskip
\begin{tabular*}{.93\linewidth}{@{\extracolsep{\fill}}lrrr@{}}
\toprule
Selected set&Preserved&Reordered&Change (points)\\\midrule
Fitted order&74.51&74.06&$-0.46$\\
Diagonal exchange&75.28&75.57&$+0.29$\\
Full exchange&75.88&75.98&$+0.10$\\
Energy ranking&76.95&76.99&$+0.03$\\\bottomrule
\end{tabular*}
\end{center}
With surviving rates fixed, energy ranking gained 2.44 points over the fitted order (95\% interval $[1.40,3.53]$). Reordering added just 0.03 points (95\% interval $[-0.54,0.60]$). Choosing the set carried most of the improvement. Both assignments still prioritize incoming directions, so their precision could matter.

\newpage
\section{What carries over?}
The catalog results raise a practical question. How similar must future queries be to the ones used during calibration? We varied the calibration data, the fitted basis and the evaluation setting.

\subsection{Changing the calibration data or basis}
Replacing the four calibration catalogs with more prose and code nearly erased the benefit of full exchange. The questions in the final test used different wording from the calibration questions, yet the presence of lookup examples still helped. We did not run the corresponding text-only control for energy ranking. Its dependence on lookup calibration remains open.

The basis also determines which directions are available. With three fresh fits on a separate sample of 32 catalogs, average gains for both rules were small and uncertain. In a separate test we shuffled the anchor intervals among rotary frequencies, keeping the same number of updates. Accuracy fell by about eight points even before selection. This single shuffle suggests that how the basis handles position deserves further study.

\subsection{Changing the task or model}
Of the external methods using at most 448 bits per old key, GRACE-Q scored highest on a separate set of changed catalogs. This adaptation of GRACE uses our scalar slots. Energy ranking outperformed it on these catalogs. The ordering reversed on average across the eight RULER tasks and two LongBench datasets we tested \citep{ruler,long}. Neither ranking nor full exchange improved reliably over the fitted order on these subsets. Differences in perplexity among the selectors were also small on prose and code.

On Llama-3.1-8B \citep{llama}, ranking improved changed-form lookup by about two points over the fitted order but remained about twenty points below dense attention. The selector recovered only a small part of the compression loss. The tokenizer, rotary frequencies and layer allocation also changed, so the comparison cannot isolate the effect of model size.

\section{Conclusion}
At a fixed cache size, a small sample of queries can help identify which directions to keep for structured lookup. The strongest evidence comes from the precision control. Once we selected the directions, changing the precision of those that survived contributed little. For a known workload, this makes energy ranking worth testing on held-out queries. The public benchmarks leave open how to choose directions for unfamiliar tasks.

\small
\paragraph{Reproducibility.} The \href{https://github.com/samkas125/static_direction_kv/tree/2da79260af6fc97bcddab6a7ae6073089fdb3c79/results}{full results} include the pilot, controls, other budgets and context lengths, external baselines, public tasks and numerical checks. To reproduce Table~1 and Figures~2 and~3, run \href{https://github.com/samkas125/static_direction_kv/blob/2da79260af6fc97bcddab6a7ae6073089fdb3c79/scripts/short_analysis.py}{\texttt{python scripts/short\_analysis.py}} from the repository root.

\newpage
\bibliographystyle{plainnat}
\bibliography{references}

@article{su2024roformer,
  author  = {Su, Jianlin and Ahmed, Murtadha and Lu, Yu and Pan, Shengfeng and Bo, Wen and Liu, Yunfeng},
  title   = {{RoFormer}: Enhanced Transformer with Rotary Position Embedding},
  journal = {Neurocomputing},
  volume  = {568},
  pages   = {127063},
  year    = {2024},
  doi     = {10.1016/j.neucom.2023.127063},
  note    = {arXiv:2104.09864}
}

@inproceedings{saxena2024eigen,
  author    = {Saxena, Utkarsh and Saha, Gobinda and Choudhary, Sakshi and Roy, Kaushik},
  title     = {Eigen Attention: Attention in Low-Rank Space for {KV} Cache Compression},
  booktitle = {Findings of the Association for Computational Linguistics: {EMNLP} 2024},
  pages     = {15332--15344},
  year      = {2024},
  doi       = {10.18653/v1/2024.findings-emnlp.899},
  note      = {arXiv:2408.05646}
}

@inproceedings{lesens2026kqsvd,
  author    = {Lesens, Damien and Rakhshan, Beheshteh T. and Rabusseau, Guillaume},
  title     = {{KQ-SVD}: Compressing the {KV} Cache with Provable Guarantees on Attention Fidelity},
  booktitle = {Proceedings of the 29th International Conference on Artificial Intelligence and Statistics ({AISTATS})},
  series    = {Proceedings of Machine Learning Research},
  volume    = {300},
  pages     = {3556--3564},
  year      = {2026}
}

@misc{whang2026dualqk,
  author = {Whang, Sunjoo and Oh, Jungjun and Kim, Minsung and Seo, Dongho and Shin, Jisu and Kielian, Gregory and Yoo, Hoi-Jun and Kim, Sangjin},
  title  = {{Dual-QK}: Sharp Queries and Flat Keys for Prunable 2-bit {KV} Caches},
  year   = {2026},
  note   = {arXiv:2610.09827}
}

@inproceedings{liu2024kivi,
  author    = {Liu, Zirui and Yuan, Jiayi and Jin, Hongye and Zhong, Shaochen and Xu, Zhaozhuo and Braverman, Vladimir and Chen, Beidi and Hu, Xia},
  title     = {{KIVI}: A Tuning-Free Asymmetric 2bit Quantization for {KV} Cache},
  booktitle = {Proceedings of the 41st International Conference on Machine Learning ({ICML})},
  series    = {Proceedings of Machine Learning Research},
  volume    = {235},
  pages     = {32332--32344},
  year      = {2024},
  note      = {arXiv:2402.02750}
}

@inproceedings{hooper2024kvquant,
  author    = {Hooper, Coleman and Kim, Sehoon and Mohammadzadeh, Hiva and Mahoney, Michael W. and Shao, Yakun Sophia and Keutzer, Kurt and Gholami, Amir},
  title     = {{KVQuant}: Towards 10 Million Context Length {LLM} Inference with {KV} Cache Quantization},
  booktitle = {Advances in Neural Information Processing Systems 37 ({NeurIPS})},
  year      = {2024},
  note      = {arXiv:2401.18079}
}

@misc{yang2025qwen3,
  author = {Yang, An and Li, Anfeng and Yang, Baosong and Zhang, Beichen and Hui, Binyuan and Zheng, Bo and others},
  title  = {{Qwen3} Technical Report},
  year   = {2025},
  note   = {arXiv:2505.09388}
}

@inproceedings{merity2017pointer,
  author    = {Merity, Stephen and Xiong, Caiming and Bradbury, James and Socher, Richard},
  title     = {Pointer Sentinel Mixture Models},
  booktitle = {International Conference on Learning Representations ({ICLR})},
  year      = {2017},
  note      = {arXiv:1609.07843}
}

@misc{thin,
 author={Yuhui Xu and Zhanming Jie and Hanze Dong and Lei Wang and Xudong Lu and others},
 title={{ThinK: Thinner Key Cache by Query-Driven Pruning}},
 year={2024}, note={\href{https://arxiv.org/abs/2407.21018}{arXiv:2407.21018}}
}

@misc{grace,
 author={Enwei Tong and Yao Zhu and Yuanchao Bai and Kai Wang and Xianming Liu and Xiangyang Ji},
 title={{Graph-Guided Adaptive Channel Elimination for KV Cache Compression}},
 year={2026}, note={\href{https://arxiv.org/abs/2604.16983}{arXiv:2604.16983}}
}

@misc{nova,
 author={Samuel Fernández-Menduiña and Amir Ziashahabi and Eduardo Pavez and Antonio Ortega and Salman Avestimehr},
 title={{Spend Bits Where Queries Look: KV Cache Vector Quantization with Attention-Preserving Transforms}},
 year={2026}, note={\href{https://arxiv.org/abs/2608.04074}{arXiv:2608.04074}}
}

@misc{cobra,
 author={Sihyeon Ha and Jaeho Lee and Yo-Seb Jeon},
 title={{KV-COBRA: KV Cache Compression via Co-Optimized Bit-Rank Allocation}},
 year={2026}, note={\href{https://arxiv.org/abs/2609.24298}{arXiv:2609.24298}}
}

@misc{ruler,
 author={Cheng-Ping Hsieh and Simeng Sun and Samuel Kriman and Shantanu Acharya and Dima Rekesh and others},
 title={{RULER: What's the Real Context Size of Your Long-Context Language Models?}},
 year={2024}, note={\href{https://arxiv.org/abs/2404.06654}{arXiv:2404.06654}}
}

@misc{long,
 author={Yushi Bai and Xin Lv and Jiajie Zhang and Hongchang Lyu and Jiankai Tang and others},
 title={{LongBench: A Bilingual, Multitask Benchmark for Long Context Understanding}},
 year={2023}, note={\href{https://arxiv.org/abs/2308.14508}{arXiv:2308.14508}}
}

@misc{llama,
 author={Aaron Grattafiori and Abhimanyu Dubey and Abhinav Jauhri and Abhinav Pandey and Abhishek Kadian and others},
 title={{The Llama 3 Herd of Models}},
 year={2024}, note={\href{https://arxiv.org/abs/2407.21783}{arXiv:2407.21783}}
}

@misc{palu,
 author={Chi-Chih Chang and Wei-Cheng Lin and Chien-Yu Lin and Chong-Yan Chen and Yu-Fang Hu and others},
 title={{Palu: Compressing KV-Cache with Low-Rank Projection}},
 year={2024}, note={\href{https://arxiv.org/abs/2407.21118}{arXiv:2407.21118}}
}

@misc{svdq,
 author={Hong, Yankun and Li, Xing and Zhen, Hui-Ling and Yu, Xianzhi and Liu, Wulong and Yuan, Mingxuan},
 title={{SVDq: 1.25-bit and 410x Key Cache Compression for LLM Attention}},
 year={2025}, note={\href{https://arxiv.org/abs/2502.15304}{arXiv:2502.15304}}
}
\end{document}